\pdfoutput=1
\documentclass[10pt,a4paper]{article}
\ifdefined\pdfminorversion\pdfminorversion=7\relax\fi
\usepackage[margin=22mm,top=23mm,bottom=21mm]{geometry}
\usepackage{fontawesome5,newtxtext,amsmath,newtxmath,microtype,graphicx,booktabs,xcolor,fancyhdr,caption}
\usepackage[numbers,sort&compress]{natbib}
\definecolor{ink}{HTML}{174F83}
\usepackage[colorlinks=true,allcolors=ink]{hyperref}
\hypersetup{pdftitle={SuperServo: How Can Precise System 0 Empower System 2 for Robotics?}}
\newcommand{\lead}[1]{\textcolor{ink}{\textbf{#1}}\enspace}
\newcommand{\R}{\mathbb R}
\newcommand{\M}{\mathbf M}
\newcommand{\Q}{\mathbf q}
\newcommand{\E}{\mathbf e}
\newcommand{\D}{\mathbf D}
\newcommand{\U}{\mathbf u}
\newcommand{\X}{\mathbf x}
\newcommand{\V}{\mathbf v}

\newcommand{\J}{\mathbf J}
\newcommand{\Z}{\mathbf z}
\newcommand{\K}{\mathbf K}

\begin{document}
\definecolor{titleink}{HTML}{151F2B}
\definecolor{byline}{HTML}{263446}
\definecolor{noteink}{HTML}{505F70}
\definecolor{hairline}{HTML}{CAD5E0}
\fancypagestyle{firstpage}{%
  \fancyhf{}
  \fancyhead[L]{\raisebox{-7pt}[0pt][0pt]{\includegraphics[width=19mm]{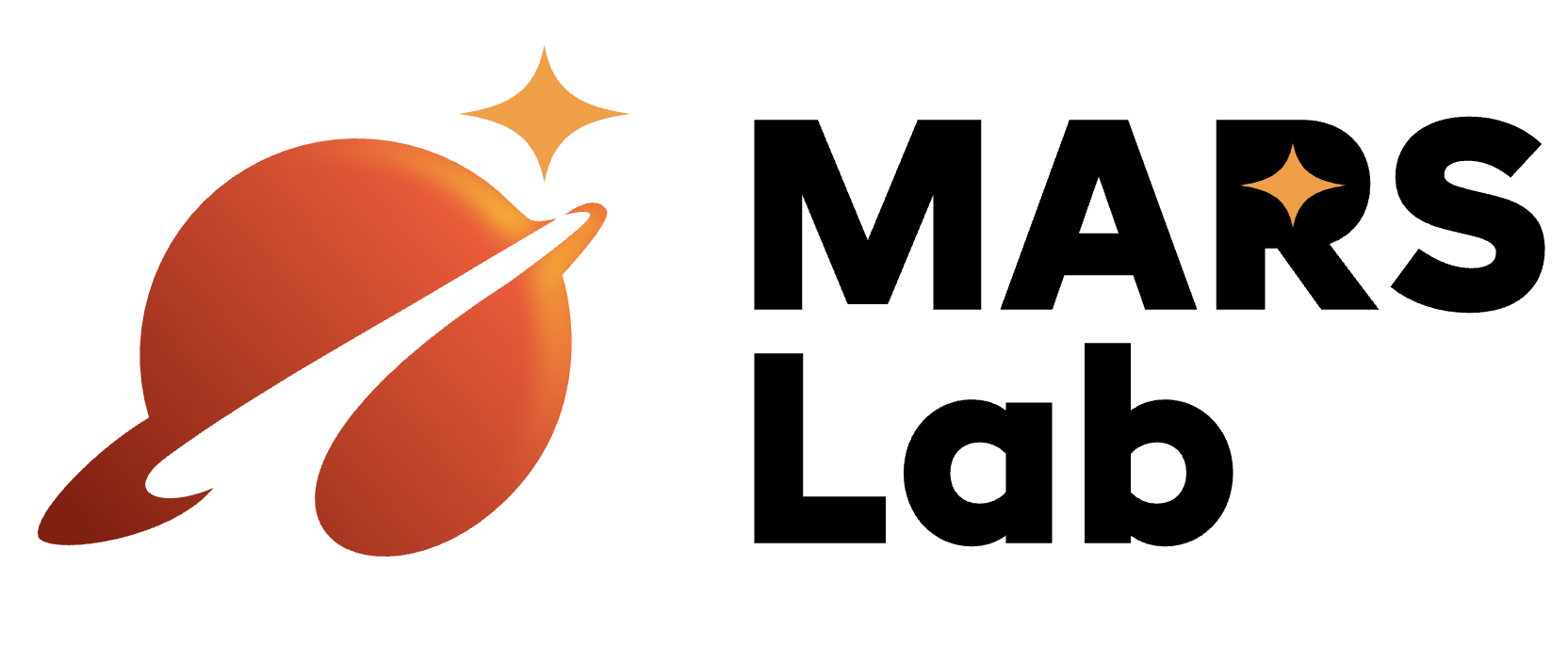}}%
    \hspace{9pt}\textcolor{hairline}{\rule[-2pt]{0.6pt}{11pt}}\hspace{9pt}%
    \small\sffamily\textcolor{noteink}{Technical Report}}
  \fancyhead[R]{\small\sffamily
    \href{https://jiajindou.com/precise-control/}{\faGlobe\, Website}\hspace{13pt}%
    \href{https://github.com/JIAjindou/SuperServo}{\faGithub\, Code}}
  \renewcommand{\headrule}{\vskip 7pt{\color{hairline}\hrule height 0.5pt}\vskip -7.5pt}
  \fancyfoot[C]{\thepage}}
\thispagestyle{firstpage}
\begingroup
\centering\setlength{\parskip}{0pt}
\vspace*{-4pt}
{\fontsize{24}{27}\selectfont\bfseries\color{titleink}%
  \textcolor{ink}{SuperServo:} How Can Precise System~0\\
  Empower System~2 for Robotics?\par}
\vspace{13pt}
{\color{byline}\hypersetup{urlcolor=byline}\fontsize{11.6}{14}\selectfont
\href{https://jiajindou.github.io/}{Jindou Jia}$^{*\dagger}$ \quad \href{https://morpheus-an.github.io/}{Tuo An}$^{*}$ \quad \href{https://kuangjizuo.com}{Kuangji Zuo}$^{*}$ \quad \href{https://zhuoyuanyu.com/}{Zhuoyuan Yu}$^{*}$\\[3pt]
\href{https://lorenzo-0-0.github.io/}{Jingliang Li} \quad \href{https://blyu413.github.io/}{Bofan Lyu} \quad \href{https://b1ue-jay.github.io/homepage/}{Jiaqi Bai} \quad \href{https://scholar.google.com/citations?user=xrXqa8AAAAAJ}{Jiahua Dong} \quad \href{https://marsyang.site/}{Jianfei Yang}$^{\dagger}$\par}
\vspace{8pt}
{\color{noteink}\hypersetup{urlcolor=noteink}\small $^{*}$Equal contribution\qquad$^{\dagger}$Corresponding authors\quad\textcolor{hairline}{\rule[-1pt]{0.55pt}{7pt}}\quad \href{mailto:jindou.jia@ntu.edu.sg}{jindou.jia@ntu.edu.sg}\enspace \href{mailto:jianfei.yang@ntu.edu.sg}{jianfei.yang@ntu.edu.sg}\par}
\endgroup
\vspace{16pt}
{\captionsetup{hypcap=false}\centering\includegraphics[width=\linewidth]{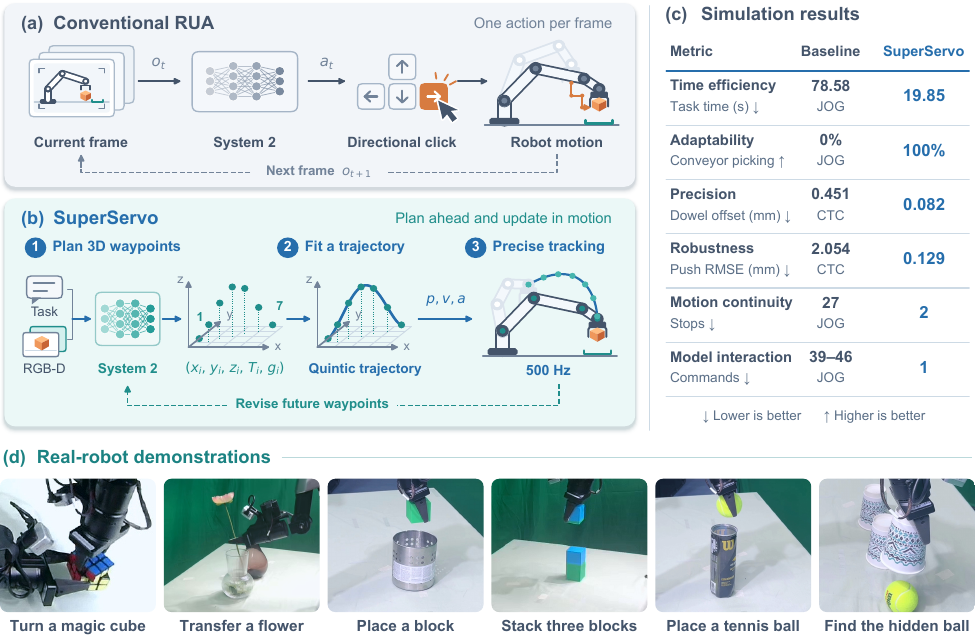}\par
\captionof{figure}{\textbf{Overview of SuperServo.} \textbf{(a)} A conventional robot-use agent moves the robot through a directional interface similar to GUMI~\citep{showharness}, with one click per observed frame. \textbf{(b)} With SuperServo, System~2 plans timed 3D waypoints from RGB-D observations, a quintic trajectory connects them, and System~0 tracks it precisely. System~2 can revise future waypoints while the robot moves. \textbf{(c)} Simulation results against the baseline named under each metric. JOG denotes the directional interface in (a). Dowel offset is the larger lateral offset of the two dowels just before entry at $0.1$\,mm clearance, and push RMSE is the tracking error under a $10$\,N lateral push. Time, stops and commands are measured in cube placement. Conveyor picking is the fraction of objects placed in the bin. \textbf{(d)} Six demonstrations on a physical robot.}\label{fig:overview}\par}
\vspace{10pt}
\begingroup\fontsize{10.5}{13.2}\selectfont
\lead{Abstract.}
A foundation model such as Skydive (System~2) can plan robot actions from visual feedback without a separately trained visuomotor policy (System~1). Between decisions, the robot relies on the low-level controller (System~0), and how accurately System~0 executes the plan determines what the model sees next. Here we introduce \textbf{SuperServo}, which combines smooth trajectory planning with precise control to execute the decisions of a foundation model. The model plans a sequence of three-dimensional waypoints and can revise them as the scene changes. The controller then tracks the trajectory and compensates for disturbances. We test SuperServo on moving targets, tight insertions, and long sequences of grasps. In simulated cube placement, Skydive needs one plan and takes $75\%$ less time than with directional control. Under a $10$\,N lateral push, the SuperServo controller reduces RMS tracking error on the same trajectory by $94\%$ relative to computed torque control. With Skydive in the loop, it also shortens block transfer by $32\%$ relative to proportional--derivative control. Six hardware demonstrations include transferring a flower, turning a magic cube, and finding a hidden ball. These results suggest that precise execution lets foundation models plan longer motions, stop less often and finish tasks faster.
\par\endgroup

\newpage
\section{Introduction}

Robotic manipulation can be understood through the interplay of three complementary systems~\citep{hierarchy}. \emph{System~2} is responsible for high-level reasoning, task planning and decision-making, a role increasingly fulfilled by general-purpose foundation models~\citep{saycan,code,vox} and robot-use agents (RUAs)~\citep{hebbian,openrua,uni}. \emph{System~1} translates these high-level decisions into motor actions, typically through learned visuomotor policies such as vision-language-action models (VLAs)~\citep{rt,openvla} and world action models (WAMs)~\citep{dream,wam}. \emph{System~0} executes these actions through low-level feedback control~\citep{modern}, continuously correcting deviations from the intended motion. Recent work accelerates agent responses~\citep{fast,spec}, predicts action chunks~\citep{act} and executes them in real time~\citep{rtc}, improves trajectory generation~\citep{ode,unified} and tunes policy execution~\citep{gains,apex}. Most of these advances strengthen the reasoning of System~2 or the motor skills of System~1, and the role of System~0 in realizing the potential of foundation models remains less explored.

Recent advances in System~2 have opened up a new possibility for robotic manipulation. Despite their strong motor skills, System~1 policies such as VLAs and WAMs often rely heavily on robot training data~\citep{openvla,dream}, and their zero-shot generalization to entirely new tasks remains challenging~\citep{zerowam}. In contrast, general-purpose foundation models possess broad knowledge and reasoning capabilities acquired through large-scale pretraining. Recent RUAs can operate robots without a separately trained System~1 policy~\citep{openrua,uni}. A physical robot demonstration~\citep{demo} illustrates how Skydive, a computer-use agent~\citep{sky}, can control a robot through a visual interface. This emerging paradigm brings the interaction between System~2 and System~0 to the forefront of embodied intelligence.

Gruenstein~\citep{demo} reports that Skydive can generate computer-use actions at about $5$\,Hz. Between successive decisions, System~2 relies on System~0 to faithfully execute the intended motion. Consider a robot carrying an object over an obstacle. If the obstacle appears, System~2 needs to revise its plan. If the arm moves lower than intended under an unexpected load, System~0 should compensate for the deviation. Without sufficiently precise control, even a correct decision can lead to unexpected observations, prompting System~2 to make additional corrections or replan. These repeated cycles of observation, reasoning and action can prolong task execution and interrupt robot motion. As System~2 becomes increasingly capable and responsive, System~0 may emerge as a critical bottleneck for embodied intelligence~\citep{hierarchy}. This leads to the central question of this work. \emph{\textbf{How can precise control in System~0 unlock the potential of System~2 for robotic manipulation?}}

To answer this question, we propose \textbf{SuperServo}, a framework that connects the general reasoning capabilities of System~2 with the precise motion execution of System~0, without requiring a separately trained System~1 policy. Our key idea is to let System~2 plan extended sequences of actions while System~0 continuously corrects execution errors between model decisions. Specifically, Skydive specifies a sequence of timed 3D waypoints and gripper actions, ranging from a single grasp to a sequence of insertions (Fig.~\ref{fig:overview}(b)). We connect these waypoints through minimum-jerk trajectory planning~\citep{jerk}, providing continuous position, velocity and acceleration references. The SuperServo controller combines computed torque control (CTC)~\citep{modern} with a nonlinear disturbance observer~\citep{ndo} to track the planned motion and compensate for disturbances. When the environment changes, System~2 can revise future waypoints while System~0 maintains continuous motion throughout the update.

We evaluate SuperServo without task-specific training in MuJoCo~\citep{mujoco}, mainly with a Franka Panda and a pair of X5 arms, and also with two Panda arms and an R1~Lite. We also demonstrate six tasks on a physical R1~Lite, including choosing which cup to lift after a shuffle and turning a magic cube. In simulation, we first investigate how the interaction between System~2 and System~0 affects end-to-end manipulation performance. With the same foundation model, our approach reduces cube-placement time by $75\%$ compared with directional control and decreases the number of intermediate stops from $27$ to two. Skydive completes the task with a single plan instead of $39$ to $46$ button presses, and single plans also cover multi-step tasks such as inserting three tubes and packing four eggs. On a moving conveyor, Skydive revises its plan during execution to grasp both objects under a slowed simulation clock. Planning then accounts for about three quarters of the task time, so the motion becomes the next part to shorten once System~2 responds faster.

We then isolate the contribution of System~0 by replaying identical timed trajectories across controllers. As the motion speeds up fourfold, proportional--derivative (PD) control meets the $1$\,mm placement tolerance at only four of seven speeds, and five with velocity feedforward, whereas the SuperServo controller meets it at all seven. At $0.1$\,mm clearance, only the SuperServo controller seats both dowels of a dual-pin insertion. Under a $10$\,N lateral push, it reduces root mean square (RMS) tracking error by $94\%$ relative to CTC, and the error stays at $0.129$\,mm when the load doubles. With Skydive in the loop, it shortens block transfer from $22.48$\,s with PD to $15.29$\,s, and it completes three of four tasks from sensor inputs alone when every motion segment is ten times shorter. Precise control in System~0 thus lets System~2 plan longer motions, stop less often and see its plans executed faster.

\section{Preliminaries}
\lead{Robot-use agents in System~2.}
An RUA observes camera images and operates the robot through a software interface~\citep{openrua,uni}. In directional interfaces such as GUMI~\citep{showharness}, each command moves the arm a short distance along one axis. The agent issues a command, observes the next frame and then chooses the next command (Fig.~\ref{fig:overview}(a)). Each step of the motion therefore costs a full cycle of observation and reasoning. Our directional control baseline follows this design.

\lead{Low-level control in System~0.}
A common paradigm in robot learning is to let a policy specify target positions and a low-level PD controller track them~\citep{gains,maniskill}. To see how this choice affects execution, consider an arm with $\ell\in\mathbb N$ joints and joint positions $\Q(t)\in\R^\ell$. Dots denote time derivatives. The joint dynamics are~\citep{modern}
\begin{equation}\label{eq:full}
 \M(\Q)\ddot{\Q}+\mathbf C(\Q,\dot{\Q})\dot{\Q}+\mathbf g(\Q)+\D\dot{\Q}
 =\boldsymbol{\tau}+\mathbf d .
\end{equation}
Here $\M(\Q)$ is the positive definite inertia matrix, $\mathbf C(\Q,\dot{\Q})\dot{\Q}$ collects the nominal \textit{Coriolis} and centrifugal torques, $\mathbf g(\Q)$ is the nominal gravity torque, and $\D$ is the diagonal viscous damping matrix. The total applied joint torque is $\boldsymbol{\tau}$, and $\mathbf d$ denotes residual torques, including those due to loads at the gripper and unexpected external disturbances.

In our simulations, all controllers we compare compensate for the same nominal terms. We write $\boldsymbol{\tau}=\mathbf C(\Q,\dot{\Q})\dot{\Q}+\mathbf g(\Q)+\U$, where $\U$ is the remaining control torque after saturation. Substituting into Eq.~\eqref{eq:full} gives
\begin{equation}\label{eq:dyn}
 \M(\Q)\ddot{\Q}+\D\dot{\Q}=\U+\mathbf d .
\end{equation}

Let $\Q_d(t)\in\R^\ell$ be the desired joint position and $\E=\Q_d-\Q$ the tracking error. Our PD baseline follows the position-control paradigm above. It receives $\Q_d$ and sets the target velocity to zero, so its command before saturation is $\U_{\rm cmd}=\K_p\E-\K_v\dot{\Q}$, where $\K_p$ and $\K_v$ are positive diagonal gain matrices. When $\U=\U_{\rm cmd}$, Eq.~\eqref{eq:dyn} yields
\begin{equation}\label{eq:pd}
 \M(\Q)\ddot{\E}+(\D+\K_v)\dot{\E}+\K_p\E
 =\M(\Q)\ddot{\Q}_d+(\D+\K_v)\dot{\Q}_d-\mathbf d .
\end{equation}

\lead{Tracking lag.}
For a segment with constant desired velocity $\V_d\in\R^\ell$ and constant disturbance $\mathbf d_0\in\R^\ell$, a steady solution of Eq.~\eqref{eq:pd} satisfies
\[
 \E_{\rm ss}=\K_p^{-1}\big((\D+\K_v)\V_d-\mathbf d_0\big).
\]
The arm can hold a stationary target exactly when the disturbance vanishes. During motion, the position error must generally supply the torque that overcomes damping. Adding velocity feedforward (FF) changes the command to $\U_{\rm cmd}=\K_p\E+\K_v\dot{\E}$. This removes $\K_v\dot{\Q}_d$ from the right side of Eq.~\eqref{eq:pd}. The acceleration, physical damping and external load still contribute to the error.

\lead{Effect of speed.}
Suppose the model asks the arm to traverse the same path in less time. For a speed multiplier $s>0$, the reference becomes $\Q_d(st)$. Its velocity scales by $s$ and its acceleration by $s^2$, so both terms that drive the error in Eq.~\eqref{eq:pd} grow as the motion speeds up. Halving the duration already quadruples the desired acceleration. A faster stream of target positions alone does not supply this acceleration to the controller. We instead derive it from the motion that joins the targets (Sec.~\ref{sec:method}).

\section{Method}\label{sec:method}
As shown in Fig.~\ref{fig:overview}(b), SuperServo connects planning in System~2 to execution in System~0 without a separately trained System~1 policy. The agent first uses visual feedback to plan a sequence of timed 3D waypoints and gripper actions (Sec.~\ref{sec:method_waypoints}). A minimum-jerk planner then connects the waypoints with a smooth trajectory, which provides the desired position, velocity and acceleration and can be revised while the robot moves (Sec.~\ref{sec:method_traj}). Finally, the low-level controller tracks the trajectory and compensates for disturbances (Sec.~\ref{sec:method_track}).

\subsection{Waypoint Planning}\label{sec:method_waypoints}
\lead{Object positions.}
We first give the agent a common frame in which to describe a grasp and its destination. Calibrated RGB-D cameras view the workspace from several directions. The interface uses color masks to select object pixels and depth to recover their positions. Let $\mathbf r\in\R^3$ denote a homogeneous pixel coordinate with last entry $1$, and let $\delta>0$ denote its depth. With camera intrinsics $\K_c\in\R^{3\times3}$, camera-to-world rotation $\mathbf R_c\in SO(3)$ and origin $\mathbf o_c\in\R^3$, we recover the point in the world frame as follows
\[
 \X=\mathbf o_c+\delta\,\mathbf R_c\K_c^{-1}\mathbf r\in\R^3 .
\]

\lead{Timed waypoints.}
In our interface, the agent reads the views, estimated positions and gripper feedback. For each waypoint $i\in\{1,\ldots,n\}$, with $n\in\mathbb N$, the agent specifies
\[
 \mathbf w_i=(\X_i,T_i,g_i),\qquad
 \X_i\in\R^3,\quad T_i>0,\quad
 g_i\in\{\mathrm{pass},\mathrm{stop},\mathrm{close},\mathrm{open}\}.
\]
Here $T_i$ is the travel time from the preceding waypoint. A pass point constrains where the gripper moves without requiring it to stop. By default, a grasp or release brings the reference to rest. This distinction lets the agent specify a long reach and a precise grasp in the same command.

\subsection{Trajectory Optimization}\label{sec:method_traj}
\lead{Minimum-jerk trajectory.}
We next turn a list of points into the position, velocity and acceleration that the arm should track. At local time $\sigma\in[0,T_i]$, we write the tool position $\mathbf p_i(\sigma)\in\R^3$ on segment $i$ as a fifth-degree polynomial with coefficients $\mathbf c_{ik}\in\R^3$ for $k=0,\ldots,5$. Following the minimum-jerk principle~\citep{jerk}, we solve
\begin{equation}\label{eq:jerk}
 \min_{\{\mathbf c_{ik}\}}\sum_{i=1}^n\int_0^{T_i}\!\|\mathbf p_i^{(3)}(\sigma)\|_2^2\,d\sigma,\qquad
 \mathbf p_i(\sigma)=\sum_{k=0}^5\mathbf c_{ik}(\sigma/T_i)^k .
\end{equation}
Here $\mathbf p_i(\sigma)$ denotes the curve ending at waypoint $\X_i$. We impose $\mathbf p_i(0)=\X_{i-1}$ and $\mathbf p_i(T_i)=\X_i$, with $\X_0\in\R^3$ the initial tool reference. Adjacent segments share their first two derivatives. We set the velocity and acceleration to zero at stops and at the end of the route. When the agent coordinates the gripper with the arm, the fingers can also move during the approach and retreat.

\lead{Closed-form solution.}
For fixed segment durations, the positions, velocities and accelerations at both endpoints determine each quintic uniquely. The three Cartesian coordinates decouple. For each coordinate, let $\mathbf y\in\R^{2m}$ collect the unknown velocities and accelerations at the $m\in\mathbb N$ pass points. Each segment's jerk is quadratic in $\sigma$ and affine in $\mathbf y$. Three-point \textit{Gauss--Legendre} quadrature therefore integrates its square exactly. We scale each jerk sample by the square root of its quadrature weight and stack the samples as $\mathbf A\mathbf y-\mathbf b$, where $\mathbf A\in\R^{3n\times 2m}$ depends on the segment durations and indices of the pass points, and $\mathbf b\in\R^{3n}$ accounts for the prescribed boundary data. For each coordinate, Eq.~\eqref{eq:jerk} thus admits the closed-form solution
\begin{equation*}
 \mathbf y^\star=\mathop{\rm arg\,min}_{\mathbf y}\|\mathbf A\mathbf y-\mathbf b\|_2^2
 =(\mathbf A^\top\mathbf A)^{-1}\mathbf A^\top\mathbf b .
\end{equation*}
The fixed initial state and continuity through acceleration give $\mathbf A$ full column rank. Indeed, a perturbation with zero jerk must be a single quadratic across all segments, and its initial position, velocity and acceleration are all zero. In practice, we solve the linear least-squares problem directly for all three coordinates without forming the inverse.

\lead{Online replanning.}
Planning and execution run asynchronously. While the agent revises upcoming waypoints, the controller continues to track the current trajectory. When an update arrives, we replan only the remaining motion and preserve the time left on the current segment. The new trajectory starts with the position, velocity, and acceleration of the original trajectory at the switch. This lets the arm change course smoothly without stopping to wait for the agent.

\subsection{Precise Tracking}\label{sec:method_track}
\lead{Joint references.}
The polynomial gives derivatives in task space. To use them at the joints, we solve inverse kinematics at a fixed tool orientation. Let $\J\in\R^{6\times\ell}$ denote the geometric \textit{Jacobian} at $\Q_d$, and let $\boldsymbol\xi_d,\dot{\boldsymbol\xi}_d\in\R^6$ be the desired tool twist and its derivative, both with zero angular components. With $\dagger$ denoting the pseudoinverse, we obtain
\[
 \dot{\Q}_d=\J^\dagger\boldsymbol\xi_d,\qquad
 \ddot{\Q}_d=\J^\dagger(\dot{\boldsymbol\xi}_d-\dot{\J}\dot{\Q}_d).
\]

\lead{Disturbance estimation.}
The torque needed to carry an object changes as the arm moves. In our earlier work, EVOLVER~\citep{evolver} learns to predict disturbances online, and FORESEER~\citep{foreseer} combines data-based learning with symbolic feedback to predict uncertainties. Here we ask how much tracking improves when we estimate the current disturbance from joint motion and applied torque alone. To this end, we combine CTC~\citep{modern} with a nonlinear disturbance observer inspired by Chen et al.~\citep{ndo}. We call the result the SuperServo controller and abbreviate it as SS when we compare controllers. For the disturbance estimate $\widehat{\mathbf d}\in\R^\ell$ and scalar gains $k_p,k_v>0$, its command before saturation is
\begin{equation}\label{eq:control}
 \U_{\rm cmd}=\M(\Q)(\ddot{\Q}_d+k_v\dot{\E}+k_p\E)+\D\dot{\Q}-\widehat{\mathbf d}.
\end{equation}
Setting $\widehat{\mathbf d}=\mathbf 0$ recovers CTC.

\lead{Observer.}
To estimate a locally constant residual without differentiating joint velocity, we use an auxiliary state $\Z\in\R^\ell$ and gain $\lambda>0$. With the applied torque after saturation, the continuous observer is
\[
 \widehat{\mathbf d}=\Z+\lambda\dot{\Q},\qquad
 \dot{\Z}=-\lambda\M^{-1}(\widehat{\mathbf d}+\U-\D\dot{\Q}).
\]
By Eq.~\eqref{eq:dyn}, $\dot{\widehat{\mathbf d}}=\lambda\M^{-1}(\mathbf d-\widehat{\mathbf d})$. For constant $\mathbf d$ and uniformly bounded positive inertia, the estimation error decays. Combining Eq.~\eqref{eq:control} with Eq.~\eqref{eq:dyn} in the absence of saturation gives
\[
 \ddot{\E}+k_v\dot{\E}+k_p\E=\M^{-1}(\widehat{\mathbf d}-\mathbf d).
\]
Thus only the uncompensated torque drives the ideal error dynamics. A constant force at the hand can produce a changing joint torque as the arm moves. We therefore evaluate the observer during transport as well as at placement.

\section{Experimental Setup}\label{sec:setup}
We evaluate SuperServo on two questions. \textbf{(1)} Does planning timed waypoints let System~2 finish tasks faster and with fewer interruptions than directional commands? \textbf{(2)} Given the same plan, how accurately does System~0 execute it, and does this accuracy carry over to the whole loop? Sec.~\ref{sec:sim} answers both in simulation, and Sec.~\ref{sec:real} shows six tasks on a physical robot. This section describes the simulated setup.

\begin{figure}[!t]
\centering\includegraphics[width=\linewidth]{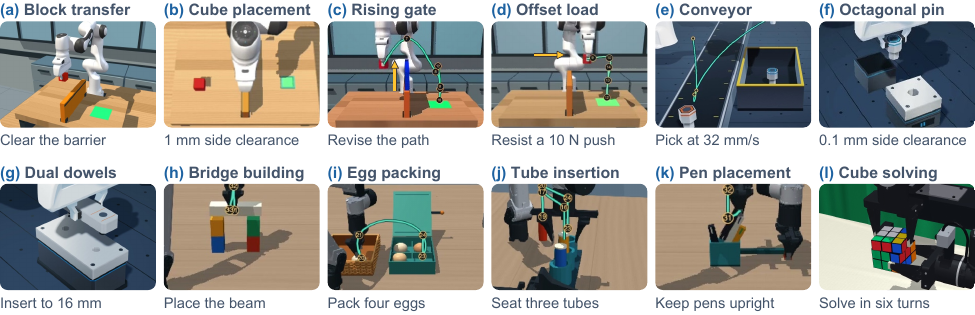}
\caption{\textbf{Manipulation tasks in MuJoCo.} \textbf{(a-g)} A Franka Panda performs the single-arm tasks. The dual-arm tasks use \textbf{(h-k)} X5 and \textbf{(l)} R1 Lite. Yellow arrows indicate gate motion and the applied force. Green curves show planned paths.}\label{fig:tasks}
\end{figure}

\lead{Tasks.}
Skydive performs eleven MuJoCo tasks (Fig.~\ref{fig:tasks}(a-k)). A Franka Panda performs the single-arm tasks (a-g), which cover transport, tight placement, moving targets, external loads and insertion. Two X5 arms perform the longer dual-arm tasks (h-k). Two further experiments test bimanual sequences, namely cube turning with an R1~Lite (Fig.~\ref{fig:tasks}(l)) and bottle opening with two Panda arms (Fig.~\ref{fig:sequences}(c)).

\lead{Baselines.}
We compare two levels of the system. At the interface level, SuperServo competes with a directional control baseline (JOG), in which Skydive clicks or holds buttons that move the arm along one axis and a PD controller executes each command. This comparison captures the combined effect of the interface, planning and control. At the controller level, we replay identical timed trajectories with PD, FF, CTC and SS.

\lead{Implementation.}
Skydive plans without task-specific training or fine-tuning. On the Panda ($\ell=7$), three cameras view the workspace from above, in front and from the side, and all four controllers run at $500$\,Hz with the same torque limits. CTC and SS share $k_p=1600$ and $k_v=80$, and the disturbance estimate of SS starts at zero with $\lambda=40$. In the dynamic tasks, the simulation clock is slowed to leave Skydive time to respond, to $0.25\times$ real time on the conveyor and $0.08\times$ at the rising gate.

\lead{Evaluation.}
Task time runs from the prompt to the end of the task and includes both planning and motion. Tracking error is the RMS distance between the tool and its reference. Placement error is the distance from the object center to its target after the object settles. We sample the tool position at $20$\,Hz and count a pause when its speed stays below $5$\,mm/s for at least $0.2$\,s during the motion. Command counts include all commands accepted by the interface. In the end-to-end comparisons, SuperServo runs once per task and JOG two or three times. The number of runs is given with each result.

\section{Simulation Results}\label{sec:sim}

\subsection{Planning Ahead}\label{sec:ahead}
We first let Skydive operate the robot through each interface and compare task time and how often the motion stops.

\begin{figure}[!t]
\centering\includegraphics[width=\linewidth]{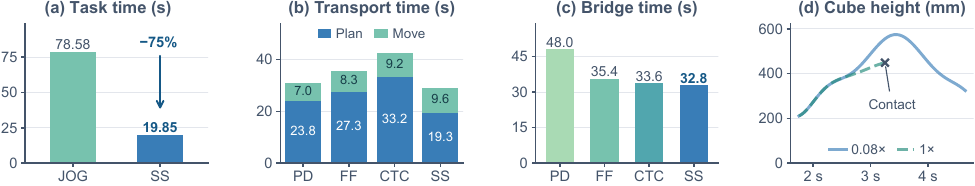}
\caption{\textbf{Task time with waypoint planning.} \textbf{(a)} Total cube-placement time, averaged over two runs for JOG. \textbf{(b)} Planning (blue) and execution (green) in the offset-load task, where Skydive plans one transport per controller. \textbf{(c)} Time to stack two supports and place a beam. \textbf{(d)} Cube height against simulated time from route onset with CTC. The cross marks contact with the rising gate at real time. With a slower clock, the arm follows a revised path over the gate.}\label{fig:time}
\end{figure}

\lead{Task time.}
In cube placement (Fig.~\ref{fig:tasks}(b)), Skydive lifts a $50$\,mm cube over a barrier and lowers it into a $52$\,mm slot. Both interfaces start from the same object coordinates, and both place the cube within $1$\,mm of the target. SuperServo completes the task in $19.85$\,s, which is \textbf{\boldmath$75\%$ less time} than the JOG mean of $78.58$\,s over two runs (Fig.~\ref{fig:time}(a)). Of these $19.85$\,s, planning takes $14.05$\,s and the motion only $5.80$\,s. The same pattern holds in the offset-load task (Fig.~\ref{fig:tasks}(d)), where Skydive plans one transport for each controller. Across the four transports, planning takes $25.92$\,s on average and the motion $8.51$\,s, so planning accounts for $75.3\%$ of the total time (Fig.~\ref{fig:time}(b)). With waypoints, the motion is no longer the main cost of a task. Most of the remaining time goes to the decision itself.

\begin{figure}[!t]
\centering\includegraphics[width=\linewidth]{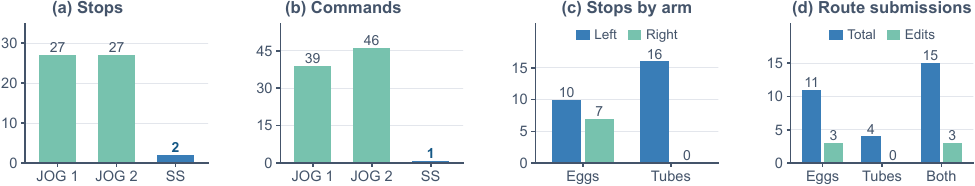}
\caption{\textbf{Pauses and model commands.} \textbf{(a,b)} Stops and interface commands in cube placement. One SuperServo command specifies $16$ waypoints. \textbf{(c)} Stops per arm with SuperServo. \textbf{(d)} Route submissions across the four waypoint controllers, broken down by task. Totals include edits.}\label{fig:interaction}
\end{figure}

\lead{Pauses and commands.}
Planning ahead also keeps the arm moving. In cube placement, each JOG run pauses $27$ times, whereas SuperServo pauses only twice for $1.40$\,s in total (Fig.~\ref{fig:interaction}(a)). Skydive submits all $16$ waypoints in \textbf{one plan} without edits, while the two JOG runs need $39$ and $46$ button presses (Fig.~\ref{fig:interaction}(b)). On the conveyor, Skydive submits four routes including updates, whereas the faster JOG run uses $15$ directional presses and seven gripper clicks. Because the same path is completed in a fraction of the time, the motion is also more dynamic. The SuperServo route lasts $5.80$ simulated seconds against $79.55$ and $68.42$\,s for JOG, and its RMS jerk, estimated from third differences of position, reaches $21.46$\,m/s$^3$ \textit{vs.} $1.84$ and $2.02$\,m/s$^3$. Jerk depends strongly on movement duration~\citep{smooth}, so this rise likely reflects the shorter motion rather than less smooth control.

\begin{figure}[!t]
\centering\includegraphics[width=\linewidth]{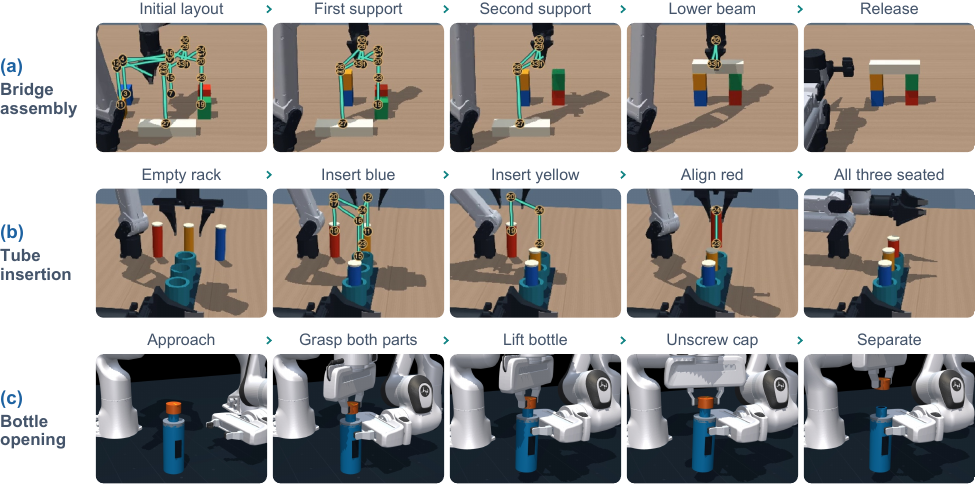}
\caption{\textbf{Multi-step plans in simulation.} The X5 arms \textbf{(a)} build a bridge and \textbf{(b)} fill a rack. Numbers mark the remaining waypoints. \textbf{(c)} Two Panda arms replay two command batches. One lifts the bottle while the other unscrews the cap. The replay takes $10.60$\,s of simulated motion, excluding planning.}\label{fig:sequences}
\end{figure}

\lead{Long sequences.}
One plan can also cover a multi-step task. In bridge building (Fig.~\ref{fig:tasks}(h)), the two X5 arms stack two supports from four blocks and lay a beam across them. A single route specifies the whole assembly (Fig.~\ref{fig:sequences}(a)), and all four waypoint controllers complete it without edits, whereas JOG times out at $180$\,s. Part of this gap may come from perception, since only the waypoint interface allows depth queries in this task. In tube insertion (Fig.~\ref{fig:tasks}(j)), one $24$-waypoint plan inserts three tubes into separate holes in $48.55$\,s without online edits (Fig.~\ref{fig:sequences}(b)). In egg packing (Fig.~\ref{fig:tasks}(i)), one plan per arm packs four eggs, closes the lid and returns home in $63.91$\,s. Across these two tasks, the four controllers need only $15$ route submissions in total, of which three are edits (Fig.~\ref{fig:interaction}(d)), and Fig.~\ref{fig:interaction}(c) shows the stops of each arm with SuperServo. In bottle opening, two command batches coordinate two Panda arms. The first lifts the bottle, and the second turns the cap a full revolution while raising it $4$\,mm before lifting it off (Fig.~\ref{fig:sequences}(c)).

\begin{figure}[!t]
\centering\includegraphics[width=\linewidth]{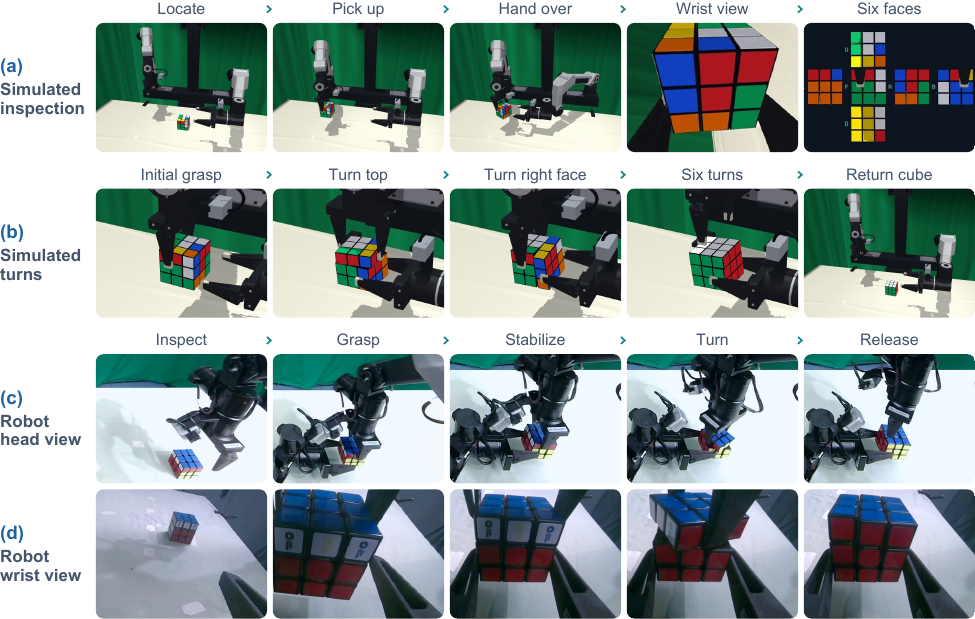}
\caption{\textbf{Bimanual cube manipulation.} \textbf{(a)} A simulated handover exposes the hidden faces. The interface assembles a net from wrist images. \textbf{(b)} Selected frames show the six-turn solution and return to the table. \textbf{(c,d)} Each column pairs synchronized views of the physical cube from the head and left wrist cameras.}\label{fig:cube}
\end{figure}

\lead{Cube turns.}
The cube task asks how much of a bimanual task System~2 can specify at once. Two R1~Lite arms pick up a cube, inspect its faces and return it to the table. Skydive selects the pickup point in a depth image (Fig.~\ref{fig:cube}(a)). A wrist rotation and a handover then expose the hidden faces. From the unfolded camera views, Skydive chooses the turns and submits them as one sequence, which the interface expands into calibrated grasps, transfers and wrist rotations. Pickup, inspection and placement are separate commands.

The simulator allows quarter turns of the upper ($U$) and right ($R$) faces in either direction. It activates the requested hinge and updates the face colors once the layer settles within $6^\circ$ of a quarter turn. For the scramble $(U\,R)^3$, Skydive selects $(R^{-1}\,U^{-1})^3$ (Fig.~\ref{fig:cube}(b)), and an offline search confirms that no shorter solution exists under this move set. The interface first accepted at most four turns per submission, so we report a repeat of the same scramble after raising this limit. The scan ends $16.85$\,s after the prompt. The six turns then run from $40.25$ to $50.38$\,s as one sequence, and the robot places the solved cube upright, $3.8$\,mm from its starting point in the table plane. Of the $54.01$\,s of wall time, motion takes $20.65$\,s. The remaining $33.36$\,s covers observation, planning, interface actions and waiting, during which physics pauses so that the cube stays still.

Across these tasks, a single plan replaces dozens of directional commands, and the arm moves without stopping between decisions. This answers question \textbf{(1)}.

\subsection{Adapting in Motion}\label{sec:adapt}
\begin{figure}[!t]
\centering\includegraphics[width=\linewidth]{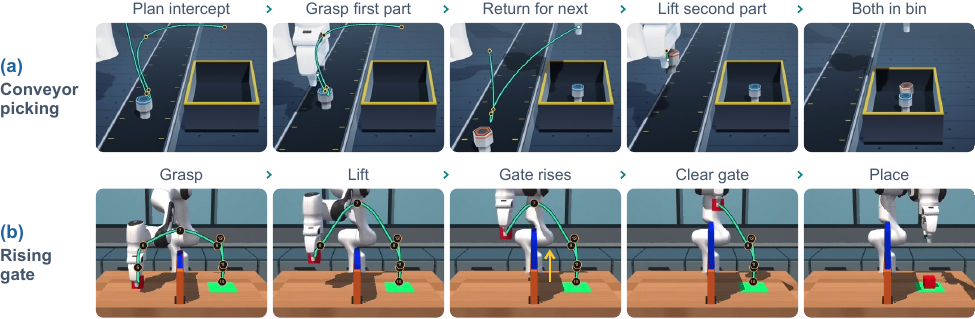}
\caption{\textbf{Revising a motion in simulation.} \textbf{(a)} The arm intercepts two parts in succession. \textbf{(b)} The arm raises the cube as the gate rises (yellow arrow). Green curves show the remaining paths. The conveyor and gate run at $0.25\times$ and $0.08\times$ real time, respectively.}\label{fig:dynamic}
\end{figure}

Planning ahead pays off only if the plan can change with the scene. We test two such changes (Fig.~\ref{fig:dynamic}). On the conveyor, the grasp point moves. At the rising gate, the target stays fixed but the path to it must change.

\lead{Moving targets.}
The conveyor moves at $32$\,mm/s (Fig.~\ref{fig:tasks}(e)). Skydive sees four camera views and can query depth, but it is not told the belt speed. It shifts the first grasp point $17$\,mm along the belt and extends the route to pick up the second object. SuperServo places \textbf{both objects} in the bin, whereas JOG delivers neither object in any of three runs. When we replay the updated trajectory, all four controllers deliver both objects. The gain on the conveyor therefore comes from revising the grasp points during execution, which the waypoint interface makes possible.

\lead{Changing the path.}
At the rising gate (Fig.~\ref{fig:tasks}(c)), Skydive raises an upcoming waypoint by $120$\,mm while the arm is moving, and the cube clears the gate in all four runs (Fig.~\ref{fig:time}(d)). The arm follows the revised path without stopping. To see how late such a correction can arrive, we script a fixed $100$\,mm upward edit with CTC. The cube clears the gate when the edit arrives $1$ or $2.5$ simulated seconds after the gate starts to rise, but not at $3.5$ or $4$\,s. Online replanning thus keeps the motion continuous, provided that System~2 responds in time.

\subsection{Precise Execution}\label{sec:precise}
We now isolate System~0 by replaying identical timed trajectories with PD, FF, CTC and SS.

\begin{figure}[!t]
\centering\includegraphics[width=\linewidth]{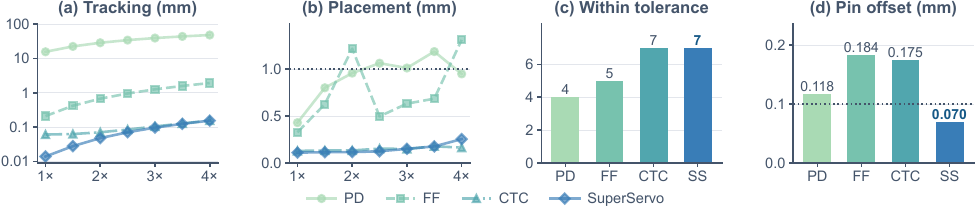}
\caption{\textbf{Following a path and reaching a target.} \textbf{(a)} RMS tool tracking error on a logarithmic scale and \textbf{(b)} settled cube center error as the commanded speed increases. \textbf{(c)} Number of speeds meeting the placement criterion out of seven. \textbf{(d)} Pin center offset just before contact in layout $5$. Dotted lines mark the $1$\,mm placement tolerance and $0.1$\,mm pin clearance.}\label{fig:speed}
\end{figure}

\lead{Speed and placement.}
In cube placement, we replay a fixed route of $12$ waypoints at seven speeds from $1\times$ to $4\times$, which shortens the motion from $10.25$ to $3.61$\,s. As Eq.~\eqref{eq:pd} predicts, the tracking error of PD grows with speed and stays above $10$\,mm (Fig.~\ref{fig:speed}(a)). CTC and SS supply the desired acceleration directly and keep the error more than two orders of magnitude lower. Both keep the cube inside the slot and within the $1$\,mm tolerance at \textbf{all seven speeds}, whereas PD and FF succeed at four and five speeds (Fig.~\ref{fig:speed}(b,c)). At the fastest setting, the cube settles $0.256$\,mm from the target with SS and $0.165$\,mm with CTC, against $0.951$\,mm with PD. Without external disturbances, acceleration feedforward is thus what keeps placement precise at high speed.

\lead{Tight insertions.}
The dual-dowel task requires both pins to enter their holes together (Fig.~\ref{fig:tasks}(g)). We replay the same arm and gripper commands with identical limits on finger opening. At $0.5$\,mm clearance per side, all four controllers seat both pins. At $0.1$\,mm, the larger of the two lateral offsets just before entry is $0.082$\,mm with SS and $0.398$ to $0.451$\,mm with the other controllers. \textbf{Only SS} seats both pins to the full depth of $16$\,mm. For the octagonal pin (Fig.~\ref{fig:tasks}(f)), we likewise reduce the clearance per side from $0.5$ to $0.1$\,mm and test three initial poses of the pin, labeled layouts $4$ to $6$. In layout $5$, SS brings the pin center within $0.070$\,mm of the hole axis before contact, while the other controllers miss it by $0.118$ to $0.184$\,mm (Fig.~\ref{fig:speed}(d)). Only SS seats the pin in this layout. No controller seats it in layout $4$, and all controllers except SS seat it in layout $6$, which suggests that at this clearance contact during insertion also shapes the outcome.

\begin{figure}[!t]
\centering\includegraphics[width=\linewidth]{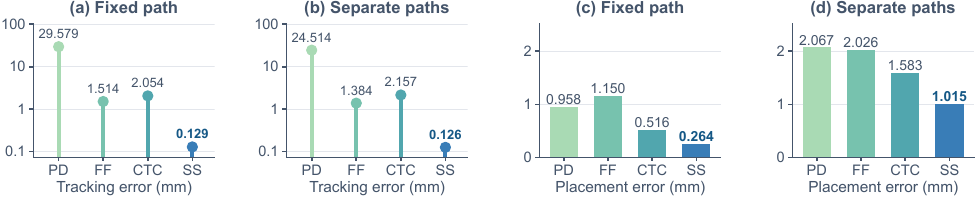}
\caption{\textbf{Carrying an off-center load under a lateral push.} \textbf{(a,b)} RMS tracking error during the push on a logarithmic scale. \textbf{(c,d)} Cube center error after release. In \textbf{(a,c)} every controller follows the same path with the same timing. In \textbf{(b,d)} Skydive plans separately for each controller.}\label{fig:load}
\end{figure}

\lead{Loads and disturbances.}
In the offset-load task (Fig.~\ref{fig:tasks}(d)), the arm carries a $0.5$\,kg cube with its center of mass offset by $6$\,mm, and a $10$\,N sideways force pushes the hand for $2.5$\,s. On the same timed path, adding the disturbance observer to CTC reduces the RMS tracking error during the push from $2.054$ to $0.129$\,mm, a \textbf{\boldmath$94\%$ reduction} (Fig.~\ref{fig:load}(a)). PD reaches $29.579$\,mm and FF $1.514$\,mm. After release, the cube settles $0.264$\,mm from the target with SS, about half the $0.516$\,mm of CTC (Fig.~\ref{fig:load}(c)). The observer helps even without the push, reducing the tracking error under the offset load from $0.763$\,mm with CTC to $0.042$\,mm. Doubling the load to $1$\,kg leaves SS unaffected. Under the same push, its error stays at $0.129$\,mm, whereas PD reaches $29.477$\,mm. Neither PD nor SS lifts $1.5$ or $2$\,kg. In contrast to placement without disturbances, the observer is thus what keeps tracking precise when the load or contact force is unknown.

\lead{Planning for each controller.}
When Skydive plans a separate path for each controller, SS tracks it with nearly the same error as the fixed path ($0.126$ \textit{vs.} $0.129$\,mm, Fig.~\ref{fig:load}(b)). Its placement error rises to $1.015$\,mm but remains the lowest of the four controllers, against $1.583$\,mm for CTC and above $2$\,mm for PD and FF (Fig.~\ref{fig:load}(d)). The increase likely comes from the release point that Skydive chooses, which the controller cannot change.

\lead{Fast execution from sensor inputs.}
We also shorten every segment duration that Skydive specifies by a factor of ten and run four Panda tasks once each with SS (Table~\ref{tab:fast}). In this setting, the planner sees only calibrated RGB-D images, and the controller uses joint encoders and a nominal robot model. Skydive also coordinates the gripper with the arm, so all $0.50$\,s of gripper motion in block transfer overlap with arm motion. Block transfer, offset load and cube placement succeed with motions of $1.60$ to $2.75$\,s and final errors below $1.5$\,mm. At the rising gate, the unchanged path already clears the obstacle, but the cube still misses its target by $83.85$\,mm.

\begin{table}[!t]
\centering\small
\caption{\textbf{Fast execution from sensor inputs.} Segment durations are shortened tenfold. The planner uses calibrated RGB-D observations, and the controller uses joint encoders and a nominal robot model. Motion is measured in simulation time. Elapsed time runs from the prompt to the end of the route and includes planning. Only the gate uses a slowed clock ($0.08\times$). Error is the distance from the object center to its target at scoring.}\label{tab:fast}
\begin{tabular*}{\linewidth}{@{\extracolsep{\fill}}lcrrr@{}}
\toprule
Task & Outcome & Motion (s) & Elapsed (s) & Final error (mm)\\
\midrule
Block transfer & Pass & 2.75 & 19.12 & 1.47\\
Offset load & Pass & 1.81 & 11.86 & 0.83\\
Cube placement & Pass & 1.60 & 14.05 & 0.73\\
Rising gate & Miss & 1.50 & 23.38 & 83.85\\
\bottomrule
\end{tabular*}
\end{table}

\lead{Effect on the whole loop.}
Precise execution also shortens tasks with Skydive in the loop. In block transfer (Fig.~\ref{fig:tasks}(a)), all four controllers use the same click interface. Over three trials per controller, the mean time from the first click to retraction falls from $22.48$\,s with PD to $17.59$\,s with FF, $17.01$\,s with CTC and $15.29$\,s with SS. In bridge building, the same waypoint interface takes $48.00$\,s with PD and $32.78$\,s with SS, with FF and CTC in between (Fig.~\ref{fig:time}(c)). The accuracy of System~0 thus translates into faster task completion for the whole system, which answers question \textbf{(2)}.

\subsection{Remaining Challenges}\label{sec:limits}
Two cases show where the full system still falls short. A precisely executed plan helps only if it arrives in time. At the rising gate on a real-time clock, only $1.17$ to $1.22$\,s separate the detection of the gate from impact, and all four runs end in contact before Skydive can revise the route (Fig.~\ref{fig:time}(d)). The $0.08\times$ clock in Sec.~\ref{sec:adapt} gives the whole loop, from image capture to command entry, $12.5$ times more wall time, and the cube then clears the gate in every run. Contact-rich placement is also still hard for the agent. In pen placement (Fig.~\ref{fig:tasks}(k)), the two X5 arms must pass four pens through a $72\times22$\,mm opening and leave them upright, and all five trials reach the $180$\,s limit. In the SuperServo trial, Skydive submits three new routes and five edits, and all four pens stay in the holder after release, but three lean by about $20^\circ$. Both cases point to the speed and judgment of System~2 as the next limit, rather than to the tracking of System~0. Both are therefore likely to be resolved as foundation models continue to grow faster and better at reasoning.

\section{Real-Robot Experiments}\label{sec:real}
We finally deploy SuperServo on a physical R1~Lite and give Skydive instructions through the robot interface (Fig.~\ref{fig:overview}(d)). On this robot, System~0 tracks the planned trajectory with PD control and velocity FF. We use the camera views of six recorded demonstrations to check object selection, placement and the response to a second instruction. Quantitative comparisons between controllers stay in simulation.

\lead{Turning a magic cube.}
After inspecting the cube, the robot holds it steady with the left gripper and turns the top layer once with the right (Fig.~\ref{fig:cube}(c,d)). In simulation, the requested face determines which hinge can rotate. On hardware, the two grippers must establish the right contacts to keep the rest of the cube still. Extending this motion to a sequence would require checking the face arrangement after each turn.

\begin{figure}[!htbp]
\centering\includegraphics[width=\linewidth]{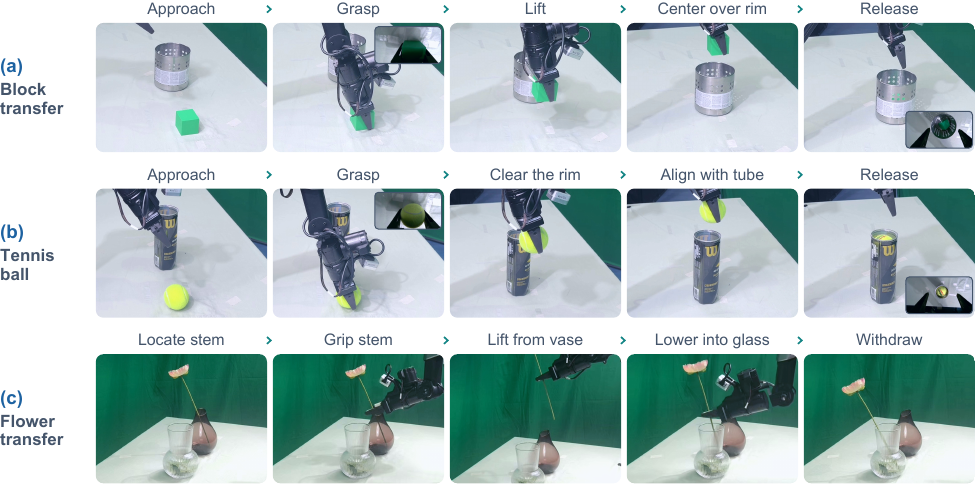}
\caption{\textbf{Object transfers on hardware.} Wrist views show the grasp and release of \textbf{(a)} a block and \textbf{(b)} a tennis ball. \textbf{(c)} The gripper guides the stem into the glass before releasing the flower.}\label{fig:transfer}
\end{figure}

\lead{Placing a block and a tennis ball.}
The robot carries a block over the rim of a metal container and releases it. To place a tennis ball in a taller tube, it lifts the ball clear of the rim before moving over the opening (Fig.~\ref{fig:transfer}(a,b)).

\lead{Transferring a flower.}
The gripper lifts the stem from the brown vase and guides its free end into the glass (Fig.~\ref{fig:transfer}(c)). The flower stays in place as the fingers withdraw.

\begin{figure}[!t]
\centering\includegraphics[width=\linewidth]{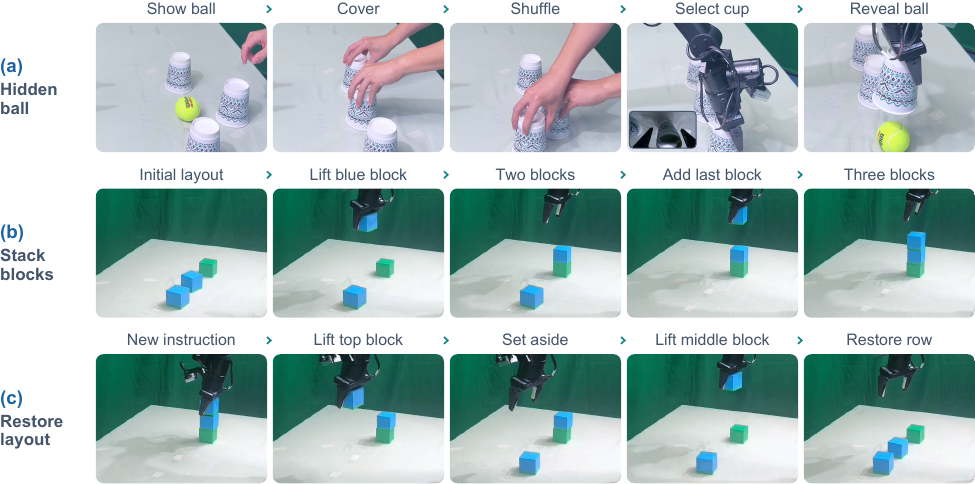}
\caption{\textbf{Human interaction on hardware.} \textbf{(a)} The operator shuffles the cups. The inset shows the selected cup from the wrist. \textbf{(b,c)} Two successive instructions ask the robot to build a stack and then restore the original layout.}\label{fig:interactive}
\end{figure}

\lead{Finding the hidden ball.}
An operator hides a ball under one of three cups and shuffles them (Fig.~\ref{fig:interactive}(a)). The robot lifts the cup that conceals the ball.

\lead{Stacking and restoring blocks.}
We place three blocks by hand. The robot stacks the two blue blocks on the green one (Fig.~\ref{fig:interactive}(b,c)). We then ask Skydive to put the blocks back. It removes the blue blocks in turn and restores the row.

\section{Conclusion}
SuperServo lets System~2 specify a sequence of timed waypoints while System~0 tracks the resulting trajectory and corrects errors between decisions. Precise System~0 empowers System~2 in two ways. First, because the motion between decisions is reliable, System~2 can plan far ahead. In simulated cube placement, a single plan replaces $39$ to $46$ directional commands and reduces total time by $75\%$. Second, precise control lets each plan run as intended and faster. Disturbance compensation reduces RMS tracking error by $94\%$ relative to CTC under a lateral push, only the SuperServo controller seats both dowels at $0.1$\,mm clearance, and block transfer with Skydive in the loop takes $15.29$\,s instead of $22.48$\,s with PD. On hardware, the robot transfers objects, turns a magic cube, finds a hidden ball, and takes apart a stack in response to a new instruction. Because planning still takes most of the task time, faster foundation models will likely make precise execution in System~0 even more important.

\begingroup\fontsize{8.7}{10.0}\selectfont
\setlength{\bibsep}{1pt}

\endgroup
\end{document}